\documentclass[letterpaper]{article} 
\usepackage{aaai2027}  
\usepackage[hyphens]{url}  
\usepackage{graphicx} 
\usepackage{natbib}  
\usepackage{caption} 
\usepackage{booktabs}
\usepackage{multirow}
\usepackage{amsmath}
\usepackage{multirow}
\usepackage{tabularx}
\usepackage{array}
\usepackage{amssymb}
\usepackage{enumitem}
\usepackage{caption}
\usepackage{xcolor}
\usepackage{colortbl}
\usepackage[most]{tcolorbox}
\newtcolorbox{mycodebox}[1][]{colback=gray!5!white,colframe=gray!75!black,listing only,breakable,title=#1}
\definecolor{shadegray}{gray}{0.92}
\title{
AuscultSafe: Learning When Not to Answer in Medical Audio-Language Models}
\author {
    Mustafa Talha İlerisoy, 
    Tsai-Ning Wang,
    Mathias Funk,
    Mykola Pechenizkiy,
    Aaqib Saeed 
}

\affiliations {
    Eindhoven University of Technology, Eindhoven, The Netherlands\\
    \{m.t.ilerisoy, t.n.wang, m.funk, m.pechenizkiy, a.saeed\}@tue.nl
}

\begin{document}
\maketitle

\begin{abstract}
As audio-language models move from classification toward open-ended clinical text generation, reliability becomes central: a system must not only produce an answer, but also judge whether that answer can be trusted. 
We study this in medical auscultation, where the question is not if the output is uncertain but where reliability breaks down. A fluent response may fail because the recording is unusable, because the model ignores the audio, or because the generation is genuinely uncertain. These three failure modes have distinct origins, they are not interchangeable, and, crucially, they are not equally visible to output confidence.
We introduce \textsc{AuscultSafe}, a selective-prediction framework that estimates response-level correctness by combining input-anomaly, audio-grounding, and output-uncertainty signals through task-specific calibration, together with \textsc{AuscultSafe-Bench}, a reliability-focused protocol spanning coverage--accuracy trade-offs, calibration, error detection, task-wise reliability, and robustness to corrupted or out-of-distribution audio. \textsc{AuscultSafe} raises accepted-case accuracy from $39.56\%$ to $53.44\%$ as coverage decreases and yields better-calibrated, more discriminative reliability estimates than output-only baselines, with consistent gains across medical and general-purpose models. Crucially, input-level failures prove nearly invisible to output-side uncertainty. Reliability in medical audio-language generation is therefore better modeled as a multi-level property of input, grounding, and output than as output confidence alone. Code: {https://github.com/mtilerisoy/AuscultSafe}
\end{abstract}

\begin{figure}[t]
\centering
\includegraphics[width=0.90\columnwidth]{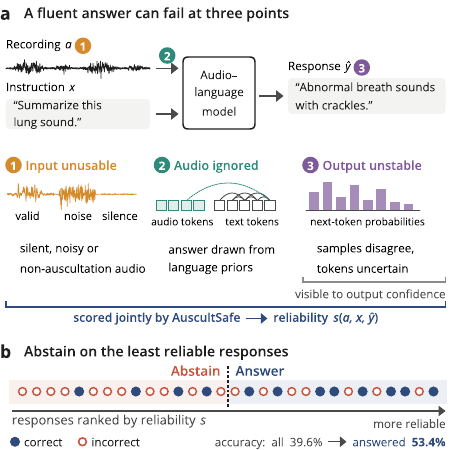}
\caption{
Knowing when not to answer. (a) A fluent response can fail at the input, the audio use, or the output. (b) \textsc{AuscultSafe} abstains on the least reliable responses.
}
\label{fig:teaser}
\end{figure}

\begin{figure*}[t]
\centering
\includegraphics[width=0.99\textwidth]{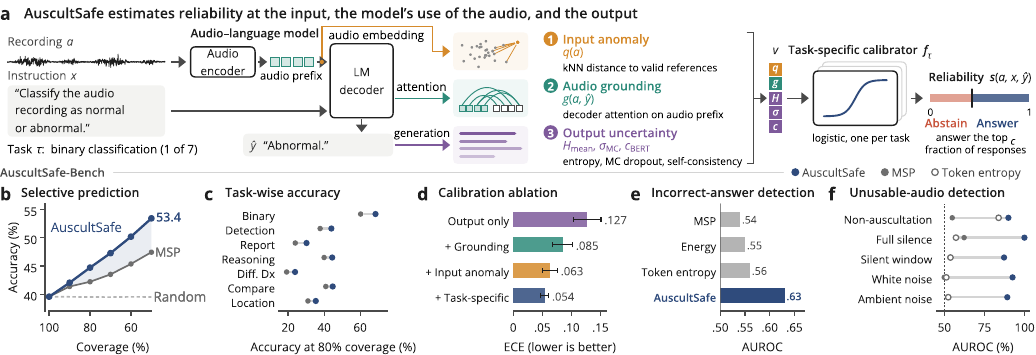}
\caption{
\textsc{AuscultSafe}. (a) Input-anomaly, audio-grounding, and output-uncertainty signals are calibrated per task into a reliability score $s(a,x,\hat{y})$ that decides when to abstain. (b--f) \textsc{AuscultSafe-Bench} results; grey: output-only baselines.
}
\label{fig:auscultsafe_overview}
\vspace{-5mm}
\end{figure*}

\section{Introduction}

A medical audio-language model can produce a confident, well-formed description of a heart murmur it never actually heard. The answer reads as authoritative, yet the acoustic evidence behind it may be ambiguous, ignored, or absent altogether. In clinical settings this gap is dangerous: an unsupported response does not look unsupported, and it can propagate into downstream decisions. 
The central question is therefore not only what a model answers or how confident it is, but where its reliability can break down and whether these locations can be told apart. Framed this way, abstention is not a single-point output-confidence problem. It is a decision about which stage of inference has failed.

Auscultation makes this question concrete. Listening to heart and lung sounds is practical, non-invasive, and cost-effective \citep{Huang2024}, but expert interpretation is difficult: diagnostic cues are brief and ambiguous, and are easily distorted by inter-observer variability, background noise, and recording conditions \citep{Huang2024,Heitmann2023}. Recent audio-language models push past fixed-label classification toward open-ended question answering and instruction following \citep{pmlr-v287-wang25b}, spanning abnormality detection, report generation, reasoning, differential diagnosis, comparison, and localization \citep{wang2026stetholm}. This move from prediction to generation is precisely what makes reliability hard: there is no fixed label to check against, and a fluent sentence can conceal an unreliable inference.

Abstention has largely been studied as an output-confidence problem: inspect the generated answer and decline when confidence is low \citep{Kompa2021,pmlr-v97-geifman19a}. We argue that this view is incomplete for multimodal clinical generation, because a response can fail at three distinct points. The input may be unusable: silent, corrupted, or not auscultation at all. The model may ignore the audio and answer from language priors, producing text that is fluent but ungrounded. Or the output may be genuinely uncertain. Critically, the first two failure modes are nearly invisible to output confidence. We find that a model handed pure silence produces output that appears no less confident than usual, so no amount of output-side calibration can flag it. Reliability must therefore be assessed where it can actually break down, not only after the answer is formed.

We introduce \textsc{AuscultSafe}, a grounding-aware selective-prediction framework that models reliability as a multi-level property. It couples an input-anomaly signal, an audio-grounding signal derived from decoder attention over the audio, and standard output-uncertainty signals, and combines them through task-specific calibration into a single response-level correctness score. The score drives one decision: retain reliable responses and abstain from likely failures. We then ask whether this is practically useful. As the system defers its least reliable responses, do the ones it keeps become more accurate and better calibrated?

Abstention pays off on both counts. On valid auscultation input, deferring the lowest-scoring half of responses raises accepted-case accuracy from $39.56\%$ to $53.44\%$, surpassing every output-only baseline, while the input-anomaly signal detects unusable audio at $91.7\%$ AUROC where output confidence stays near chance. Our contributions are threefold:

\begin{itemize}

    \item \textbf{\textsc{AuscultSafe}: a multi-level reliability framework for selective medical audio-language generation.} Rather than treating abstention as an output-confidence problem, it estimates reliability at the input, the model's use of the audio, and the output, and fuses these signals through task-specific calibration into a response-level correctness score for retaining reliable answers and abstaining from likely failures.

    \item \textbf{\textsc{AuscultSafe-Bench}: a reliability-focused benchmark and protocol for medical audio-language models.} We formalize the question of \emph{when not to answer} and evaluate it through coverage--accuracy trade-offs, task-wise selective prediction, calibration, incorrect-answer detection, and controlled corruption and out-of-distribution tests.

    \item \textbf{A systematic study of reliability in medical audio-language generation.} We benchmark confidence and uncertainty baselines, isolate the contribution of each reliability level, and show that the gains transfer across general-purpose audio-language backbones.
\end{itemize}

\section{Related Work}

\subsection{Medical Audio-Language Models}
Recent medical audio-language models extend cardiopulmonary analysis beyond fixed-label classification by pairing audio with natural-language instructions. CaReAQA studies question answering over cardiac and respiratory recordings \citep{pmlr-v287-wang25b}, and StethoLM introduces a cardiopulmonary audio-language model together with StethoBench, spanning seven auscultation task categories \citep{wang2026stetholm}. These systems are optimized and evaluated for answer correctness; whether a model should abstain when its answer is unreliable remains largely unaddressed, and is the question we take up.

\subsection{Hallucination, Grounding, and Abstention}
A generative model can produce fluent output unsupported by its input, so correctness alone does not capture reliability. In text, hallucination is often detected through repeated sampling: SelfCheckGPT flags unsupported claims via disagreement across samples \citep{manakul-etal-2023-selfcheckgpt}, and semantic-entropy methods measure uncertainty over semantically equivalent answers \citep{Farquhar2024,kuhn2023semantic}. We adopt stochastic generation in the same spirit, as one of several response-level signals.

Grounding is the audio-specific form of this problem: a large audio-language model may answer from language priors while ignoring the acoustic evidence, and dedicated probes show such models hallucinate sound events absent from the input \citep{kuan2024understanding}. We estimate grounding from decoder attention over audio-prefix tokens. Because attention weights are an imperfect account of model behavior \citep{jain2019attention}, we treat this signal as a proxy and validate it empirically through a controlled audio-substitution test rather than as an explanation of the model's reasoning.

A related line trains models to withhold answers when their internal knowledge is unreliable \citep{jiang-etal-2021-know,kadavath2022language}. Our setting differs: we decide whether to accept an \emph{already-generated} clinical response by jointly considering input validity, apparent acoustic grounding, and output uncertainty.

\subsection{Selective Prediction, Calibration, and OOD Scoring}
Selective prediction adds a reject option that trades coverage for higher accepted-case accuracy \citep{el2010foundations,pmlr-v97-geifman19a}, which is especially valuable in clinical AI, where acting on an unreliable prediction can be unsafe \citep{Kompa2021}. Reliability also depends on calibration: neural networks are frequently miscalibrated \citep{pmlr-v70-guo17a}, and language-model probabilities do not always track correctness \citep{jiang-etal-2021-know}. We therefore learn a task-specific mapping from heterogeneous signals to response-level correctness rather than trusting raw confidence. Beyond the output, OOD detection identifies atypical inputs using scores such as maximum softmax probability \citep{hendrycks2017a_MSP}, energy \citep{NEURIPS2020_Energy_Score}, and deep nearest-neighbor distance \citep{pmlr-v162-sun22d, bukhsh2023out}; in medicine, distribution shift arises naturally from changes in acquisition or patient population \citep{Koch2024,Young2021}.

These directions address input atypicality, audio grounding, and output uncertainty in isolation. \textsc{AuscultSafe} unifies them into a single grounding-aware, task-calibrated selective-prediction score for medical audio-language generation, and we show that the upstream signals capture failures that output confidence alone cannot.

\section{Methodology}
\label{sec:methodology}

We introduce \textsc{AuscultSafe}, a selective-prediction framework for medical audio-language models. Given an auscultation recording, a clinical instruction, and a generated response, it estimates whether the response should be accepted or deferred. Following the three failure points identified earlier, \textsc{AuscultSafe} does not rely on output confidence alone but leverages signals from three stages of inference: whether the \emph{input} is a usable recording, whether the model \emph{uses} that recording, and whether the \emph{output} is stable. We instantiate the full framework on StethoLM, whose audio-prefix architecture exposes both audio embeddings and decoder attention over audio-prefix tokens. Figure~\ref{fig:auscultsafe_overview} gives an overview.

\subsection{Problem Formulation}

Let \(a\) denote an auscultation recording, \(x\) a clinical instruction, and \(\hat{y}=(\hat{y}_1,\ldots,\hat{y}_T)\) the generated response. We estimate a response-level reliability score
\[
s(a,x,\hat{y}) \in [0,1],
\]
where larger values indicate a higher estimated probability that the response is correct. The score is produced by a task-specific calibrator applied to a feature vector
\[
v(a,x,\hat{y}) =
\big[\, v_{\text{in}} \;\big|\; v_{\text{grd}} \;\big|\; v_{\text{out}} \,\big],
\]
whose three blocks measure input anomaly, audio grounding, and output uncertainty, respectively. Responses with high \(s\) are accepted and the remainder are deferred.

\subsection{Input-Anomaly Safeguard}
\label{ssec:input-gate}

The first failure mode is an unusable input: the audio may be missing, corrupted, or atypical relative to valid auscultation recordings. Let \(e(a)\in\mathbb{R}^d\) be the backbone audio embedding and \(\tilde e(a)=e(a)/\lVert e(a)\rVert_2\) its \(L_2\)-normalized form. Given a reference set \(\mathcal{R}\) of valid audio embeddings, we compute a \(k\)-nearest-neighbor anomaly score
\[
q(a) =
\frac{1}{k}
\sum_{j=1}^{k}
\bigl\lVert \tilde e(a)-\tilde e(a_j) \bigr\rVert_2,
\]
where \(a_1,\ldots,a_k\) are the \(k\) nearest references to \(a\) in normalized embedding space (\(k=5\)). Larger \(q(a)\) means the input is less similar to valid training audio.

\(q(a)\) serves two roles: a continuous calibrator feature capturing residual atypicality among \emph{valid} inputs (Tables~\ref{tab:main},~\ref{tab:cross_model}), and a detector of out-of-distribution audio under corruption (Table~\ref{tab:input_quality}). We deliberately fix no rejection threshold, since the operating point is deployment-specific and depends on the cost of a false positive. This safeguard is not offered as a new OOD algorithm; its role is to show that input-level failures are invisible to output-side uncertainty and therefore demand a separate signal.

\subsection{Audio-Grounding Attention Score}
\label{ssec:grounding}

The second failure mode is a valid recording that the model ignores, answering from language priors instead of the acoustic evidence. We estimate grounding from how much decoder attention the generated tokens place on the audio prefix. Let \(\mathcal{A}\) be the set of fixed-length audio-prefix positions, \(\mathcal{L}\) the decoder layers, and \(\mathcal{H}\) the attention heads, and let \(\alpha^{(\ell,h)}_{t,i}\) be the attention from generated token \(\hat{y}_t\) to input position \(i\) at layer \(\ell\), head \(h\). We use all returned layers and heads rather than a hand-picked subset. The audio-attention mass at token \(t\) is
\[
m_t(a,\hat{y}) =
\sum_{\ell\in\mathcal{L}}
\sum_{h\in\mathcal{H}}
\sum_{i\in\mathcal{A}}
\alpha^{(\ell,h)}_{t,i},
\]
the total 
attention that token \(t\) devotes to audio, across
layers and heads. The response-level grounding score averages this over the response length,
\[
g(a,\hat{y}) = \frac{1}{T}\sum_{t=1}^{T} m_t(a,\hat{y}),
\]
so higher values mean generated tokens attend more strongly to the audio prefix. Being normalized, 
\(g\) is comparable across responses of different lengths and across tasks. Consistent with the caveat that attention is not explanation, we treat \(g\) as an internal proxy for audio use, and validate it directly through the audio-substitution probe of Experiments Section rather than claiming it certifies clinical grounding.

\subsection{Output-Uncertainty Quantification}
\label{ssec:uncertainty}

The third failure mode is uncertain or unstable generation, captured by three output signals. At step \(t\), with token distribution \(p_t(v)=p_\theta(v\mid a,x,\hat{y}_{<t})\), we compute the mean token entropy \cite{10.1162/tacl_a_00330_Token_Entropy}
\[
H_{\mathrm{mean}}=\frac{1}{T}\sum_{t=1}^{T}
\Bigl(-\sum_{v\in\mathcal{V}} p_t(v)\log p_t(v)\Bigr),
\]
where larger values indicate greater predictive uncertainty. We complement this single-pass signal with two sampling-based measures of response instability, using pairwise BERTScore \cite{zhang2020bertscore} to compare generations. For \textbf{weight-space instability} \(\sigma_{\mathrm{MC}}\), we enable LoRA-adapter dropout and draw \(M\) responses at a fixed temperature \cite{pmlr-v48-gal16_MC_Dropout}; \(\sigma_{\mathrm{MC}}\) is one minus their mean pairwise BERTScore. For \textbf{decoding-space stability} \(c_{\mathrm{BERT}}\), we disable dropout and draw \(K\) responses across temperatures; \(c_{\mathrm{BERT}}\) is their mean pairwise BERTScore. The two are complementary: one probes sensitivity to the parameters, the other to the decoding distribution (Appendices~A.1, C.1). 

\subsection{Task-Specific Reliability Calibration}
\label{ssec:calibration}

Clinical task categories differ in answer format, difficulty, and error distribution, so a single global mapping from signals to correctness is a poor fit. We instead fit a lightweight calibrator \(f_\tau\) per task category \(\tau\),
\begin{equation*}
\begin{aligned}
s(a,x,\hat{y}) &= f_{\tau(x)}\bigl(v(a,x,\hat{y})\bigr),\\
v &= \bigl[\, q,\; g,\; H_{\mathrm{mean}},\; \sigma_{\mathrm{MC}},\; c_{\mathrm{BERT}} \,\bigr],
\end{aligned}
\end{equation*}
where \(\tau(x)\) is the task of instruction \(x\). Each \(f_\tau\) is a logistic regression trained with binary cross-entropy on response-level correctness labels from a held-out calibration split; labels come from the LLM-judge protocol specified in Experiments Section. As an orientation convention, features whose raw direction indicates lower reliability (\(q\), \(H_{\mathrm{mean}}\), \(\sigma_{\mathrm{MC}}\)) are sign-flipped so that larger values consistently mean more reliable. Calibrators are frozen before test-time evaluation; further implementation details are in Appendix~A.2.

\subsection{Selective Prediction}

At inference, each response receives a score \(s(a,x,\hat{y})\). For a target coverage \(c\in[0.5,1]\), we sort examples by descending reliability and accept the top fraction. Let \(N\) be the number of examples and \(\pi\) the descending-reliability ordering; the accepted set is
\[
\mathcal{S}_c = \{\pi_1,\ldots,\pi_{\lceil cN\rceil}\}.
\]
At full coverage all responses are retained, and as \(c\) decreases the system abstains from progressively lower-scoring responses. A useful reliability score therefore raises accepted-case accuracy as coverage falls, which is the primary quantity we report.

\begin{table}[t]
\centering
\footnotesize
\setlength{\tabcolsep}{4pt}
\renewcommand{\arraystretch}{1.25}
\begin{tabularx}{\columnwidth}{@{}
    >{\raggedright\arraybackslash}p{2.15cm}
    >{\raggedright\arraybackslash}X
    >{\raggedright\arraybackslash\scriptsize}p{1.35cm}@{}}
\toprule
\textbf{Track} & \textbf{Protocol} & \textbf{Metric} \\
\midrule
\multicolumn{3}{@{}l}{\textit{Primary tracks}} \\
Selective prediction  & Retain highest-scoring fraction & Acc@Cov. \\
Task-wise perf.       & Accepted-case accuracy per task & Task Acc. \\
Calibration           & Reliability vs.\ correctness     & ECE \\
Error detection       & Rank errors as less reliable     & AUROC, FPR95 \\
Input robustness      & Valid vs.\ five failure modes    & AUROC, FPR95 \\
\addlinespace[2pt]
\multicolumn{3}{@{}l}{\textit{Additional analyses}} \\
Grounding sensitivity & Swap audio, fix instr./response  & $\Delta g$, W, KS \\
Cross-backbone        & Scores across models             & Acc@Cov. \\
\bottomrule
\end{tabularx}
\caption{The \textsc{AuscultSafe-Bench} evaluation protocol: five primary reliability tracks and two additional analyses.}
\label{tab:auscultsafe-bench}
\end{table}

\begin{table*}[t]
\centering
\setlength{\tabcolsep}{4pt}
\renewcommand{\arraystretch}{1.2}
\resizebox{\textwidth}{!}{%
\begin{tabular}{lccccccc|ccccc}
\toprule
\multirow{2}{*}{\textbf{Method}}
& \multicolumn{7}{c|}{\textbf{Task-wise Acc@80 (\%)} $\uparrow$}
& \multicolumn{5}{c}{\textbf{Overall Acc@Coverage (\%)} $\uparrow$} \\
\cmidrule(l{3pt}r{3pt}){2-8}
\cmidrule(l{3pt}r{3pt}){9-13}
& Binary & Detect. & Report & Reason & Diff. & Compare & Location
& 90 & 80 & 70 & 60 & 50 \\
\midrule
Random
& 65.34 & 38.90 & 26.39 & 41.35 & 21.46 & 42.69 & 31.12
& 39.53 & 39.50 & 39.48 & 39.53 & 39.51 \\
MSP \cite{hendrycks2017a_MSP}
& 62.01 & 41.25 & 27.44 & 43.45 & 20.90 & 44.38 & 32.75
& 41.36 & 42.20 & 43.51 & 45.36 & 47.44 \\
Energy \cite{NEURIPS2020_Energy_Score}
& 63.02 & 41.07 & 27.52 & 43.76 & 20.61 & 43.77 & 31.05
& 41.07 & 41.67 & 42.05 & 41.04 & 43.45 \\
Token entropy \cite{10.1162/tacl_a_00330_Token_Entropy}
& 64.99 & 40.20 & 26.72 & 40.77 & 20.62 & 42.96 & 33.44
& 40.29 & 41.10 & 42.39 & 43.84 & 45.46 \\
\(\sigma_{\mathrm{MC}}\) \cite{pmlr-v48-gal16_MC_Dropout}
& 65.60 & 36.40 & 26.72 & 39.33 & 21.26 & 41.16 & 30.23
& 36.88 & 37.11 & 37.09 & 37.52 & 37.70 \\
\(c_{\mathrm{BERT}}\) \cite{manakul-etal-2023-selfcheckgpt}
& 64.99 & 36.95 & 25.38 & 38.47 & 21.79 & 44.04 & 31.19
& 38.83 & 37.60 & 37.38 & 37.45 & 37.65 \\
\midrule
\rowcolor{shadegray} \textbf{\textsc{AuscultSafe}}
& \textbf{68.54} & \textbf{44.02} & \textbf{30.23} & \textbf{44.48}
& \textbf{22.12} & \textbf{44.76} & \textbf{35.37}
& \textbf{42.03} & \textbf{44.71} & \textbf{47.27} & \textbf{50.19} & \textbf{53.44} \\
\bottomrule
\end{tabular}%
}
\caption{
Selective prediction on \textsc{AuscultSafe-Bench} (StethoLM backbone). Accepted-case accuracy (\%) after abstaining from the lowest-scoring responses under each reliability score. \emph{Left}: per-task accuracy at $80\%$ coverage across the seven task categories. \emph{Right}: task-size--weighted accuracy from $90\%$ down to $50\%$ coverage. All methods share the same $39.56\%$ accuracy at full ($100\%$) coverage, so every column reflects ranking quality alone. Each result is the average over 5 seeded runs. Higher is better; bold marks the best value per column.
}
\label{tab:main}
\end{table*}

\section{\textsc{AuscultSafe-Bench}}
\label{sec:auscultsafe-bench}

Existing medical audio-language benchmarks target answer correctness and offer no way to test whether a model knows when to abstain. \textsc{AuscultSafe-Bench} fills this gap.

\paragraph{Data composition.}
The benchmark comprises $16{,}949$ instruction--response pairs of real heart, lung, and cough auscultation, assembled from nine public clinical audio corpora, StethoBench  \citep{wang2026stetholm}. Crucially for a reliability benchmark, roughly one fifth of the pairs ($3{,}321$; $19.59\%$) in StethoBench come from sources unseen during backbone training and are treated as out-of-distribution, so accepted-case accuracy and input anomaly are measured under genuine distribution shift rather than in-distribution only. Each pair belongs to one of seven cardiopulmonary tasks: detection, binary classification, clinical reporting, differential diagnosis, diagnostic reasoning, comparative analysis, and location-based analysis, spanning closed-form decisions and open-ended clinical generation. A reliability score must therefore generalize across heterogeneous answer formats rather than a single question type. Appendix~B.1 reports the full per-task and per-source composition, including source datasets and in/out-of-distribution splits.

\paragraph{Evaluation tracks.}
\textsc{AuscultSafe-Bench} evaluates response-level reliability along five tracks, summarized in Table~\ref{tab:auscultsafe-bench}: selective prediction (accepted-case accuracy as coverage falls), task-wise performance (the same, per task category), calibration (agreement between reliability and empirical correctness), incorrect-answer detection, and input robustness (separating valid audio from failure conditions). Two further analyses probe grounding sensitivity and cross-backbone transfer. Free-text responses receive binary reference-consistency labels from an LLM judge, i.e., GPT-5-mini \cite{openai2025gpt5} (Appendix~B.2), which serve both as the calibration target and as the outcome for selective prediction and error detection.

\paragraph{Controlled reliability probes.}
Input robustness is stress-tested with five conditions that isolate distinct failures: non-auscultation audio (out-of-domain input), full silence (missing evidence), a silent window (partial signal loss), additive white noise, and additive ambient noise (environmental interference), constructed from FSD50K {\cite{fonseca2022_FSD50k} clips and additive noise as detailed in Appendix~B.3. Grounding sensitivity is probed by fixing the instruction while replacing the recording with valid in-domain audio whose clinical content \emph{contradicts} the original; because the substitute is still real auscultation, a drop in \(g(a,\hat{y})\) isolates sensitivity to audio relevance rather than to the mere presence of audio. We report this as a population-level effect rather than a per-example mismatch detector.

\begin{table*}[t]
\centering
\setlength{\tabcolsep}{5pt}
\renewcommand{\arraystretch}{1.2}
\resizebox{0.99\textwidth}{!}{%
\begin{tabular}{l cc cc cc cc cc | cc}
\toprule
\multirow{2}{*}{\textbf{Method}}
& \multicolumn{2}{c}{\textbf{Non-auscultation}}
& \multicolumn{2}{c}{\textbf{Fully Silent}}
& \multicolumn{2}{c}{\textbf{Silent Window}}
& \multicolumn{2}{c}{\textbf{White Noise}}
& \multicolumn{2}{c|}{\textbf{Ambient Noise}}
& \multicolumn{2}{c}{\textbf{Mean}} \\
\cmidrule(lr){2-3}\cmidrule(lr){4-5}\cmidrule(lr){6-7}\cmidrule(lr){8-9}\cmidrule(lr){10-11}\cmidrule(lr){12-13}
& AUROC & FPR95 & AUROC & FPR95 & AUROC & FPR95 & AUROC & FPR95 & AUROC & FPR95 & AUROC & FPR95 \\
& $\uparrow$ & $\downarrow$ & $\uparrow$ & $\downarrow$ & $\uparrow$ & $\downarrow$ & $\uparrow$ & $\downarrow$ & $\uparrow$ & $\downarrow$ & $\uparrow$ & $\downarrow$ \\
\midrule
MSP \cite{hendrycks2017a_MSP}
& 54.9 & 91.9 & 58.4 & 87.5 & 53.4 & 92.2 & 49.9 & 95.9 & 52.0 & 96.6 & 53.7 & 92.8 \\
Energy \cite{NEURIPS2020_Energy_Score}
& 52.0 & 95.9 & 56.4 & 97.4 & 53.2 & 95.6 & 49.7 & 95.5 & 50.0 & 95.2 & 52.3 & 95.9 \\
Token entropy \cite{10.1162/tacl_a_00330_Token_Entropy}
& 83.8 & \textbf{41.6} & 57.2 & 92.5 & 53.8 & 92.6 & 51.2 & 95.0 & 52.4 & 95.0 & 59.7 & 83.3 \\
\midrule
\rowcolor{shadegray} \textbf{\textsc{AuscultSafe}}
& \textbf{89.9} & 46.5 & \textbf{99.9} & \textbf{0.05} & \textbf{87.2} & \textbf{50.4}
& \textbf{92.5} & \textbf{20.9} & \textbf{89.2} & \textbf{43.0} & \textbf{91.7} & \textbf{32.2} \\
\bottomrule
\end{tabular}%
}
\caption{
Detection of unusable audio. AUROC ($\uparrow$) and FPR95 ($\downarrow$) for separating valid auscultation from five classes of unreliable input. Output-side confidence is near chance on every corruption except non-auscultation audio, whereas the input-anomaly safeguard detects all five, confirming that input-level failures are not observable from the output distribution alone. Bold marks the best value per column; the \textsc{AuscultSafe} row is shaded.
}
\label{tab:input_quality}
\end{table*}

\begin{table}[t]
\centering
\footnotesize
\setlength{\tabcolsep}{4pt}
\renewcommand{\arraystretch}{1.1}
\resizebox{\columnwidth}{!}{%
\begin{tabular}{llccc}
\toprule
\textbf{Backbone} & \textbf{Method}
& \textbf{@100} & \textbf{@80} $\uparrow$ & \textbf{@50} $\uparrow$ \\
\midrule
\multirow{4}{*}{Qwen2.5-Omni-7B}
& MSP           & 18.82 & 20.92 & 24.65 \\
& Energy        & 18.82 & 20.72 & 24.05 \\
& Token entropy & 18.82 & 20.55 & 23.47 \\
& \textbf{\textsc{AuscultSafe}} & 18.82 & \textbf{21.23} & \textbf{26.43} \\
\midrule
\multirow{4}{*}{Audio Flamingo 3}
& MSP           & 23.65 & 26.32 & 31.76 \\
& Energy        & 23.65 & 26.05 & 30.88 \\
& Token entropy & 23.65 & 25.81 & 30.41 \\
& \textbf{\textsc{AuscultSafe}} & 23.65 & \textbf{27.16} & \textbf{33.26} \\
\midrule
\multirow{4}{*}{Audio Flamingo Next}
& MSP           & 24.10 & 26.58 & 31.42 \\
& Energy        & 24.10 & 26.28 & 30.74 \\
& Token entropy & 24.10 & 26.01 & 30.93 \\
& \textbf{\textsc{AuscultSafe}} & 24.10 & \textbf{27.45} & \textbf{33.87} \\
\midrule
\multirow{4}{*}{StethoLM}
& MSP           & 39.56 & 42.20 & 47.44 \\
& Energy        & 39.56 & 41.67 & 43.45 \\
& Token entropy & 39.56 & 41.10 & 45.46 \\
& \textbf{\textsc{AuscultSafe}} & 39.56 & \textbf{44.71} & \textbf{53.44} \\
\bottomrule
\end{tabular}%
}
\caption{
Cross-backbone selective prediction. Accepted-case accuracy (\%) at $100/80/50\%$ coverage for three general-purpose backbones and the medical StethoLM. All methods share each backbone's full-coverage accuracy, so Acc@80/50 reflect ranking quality. Bold: best per backbone and coverage.
}
\label{tab:cross_model}
\end{table}

\section{Experiments}
\label{sec:experiments}

\subsection{Evaluation Setup}

\paragraph{Data and splits.}
We evaluate on the $16{,}949$ pairs of \textsc{AuscultSafe-Bench}. Reliability calibrators are fitted on a task-stratified $20\%$ subset, and the disjoint remaining $80\%$ forms the evaluation set. The input-anomaly reference bank is built from an unlabeled $20\%$ sample of the backbone's training split, drawn across recording sources and never overlapping the evaluation data. All preprocessing, feature transformations, and calibrator parameters are frozen before evaluation.

\paragraph{Models and baselines.}
Unless noted, StethoLM is the default backbone. We compare \textsc{AuscultSafe} against random ranking and five output-derived baselines: sequence-averaged maximum softmax probability (MSP) \cite{hendrycks2017a_MSP}, energy score \cite{NEURIPS2020_Energy_Score}, mean token entropy \cite{10.1162/tacl_a_00330_Token_Entropy}, MC-dropout disagreement \cite{pmlr-v48-gal16_MC_Dropout}, and generation self-consistency. To test whether the multi-level formulation is backbone-specific, cross-backbone experiments additionally consider Qwen2.5-Omni-7B \cite{Qwen2.5-Omni}, Audio Flamingo~3 \cite{goel2025audio}, and Audio Flamingo Next \cite{ghosh2026audioflamingonextnextgeneration}, with the calibrators refitted independently for each backbone.

\paragraph{Evaluation protocol.}
Free-text correctness is assigned by an LLM judge (GPT-5-mini \cite{openai2025gpt5}) using the judging prompt in Appendix~B.2. Selective prediction is evaluated from $100\%$ to $50\%$ coverage in $10\%$ steps, with task-wise accuracy reported at $80\%$. Calibration uses Expected Calibration Error (ECE); incorrect-answer and input-failure detection use AUROC and FPR95, where FPR95 is the false-positive rate at $95\%$ true-positive rate. Grounding sensitivity is reported as the relative change in the grounding score together with two non-parametric measures of how far the whole grounding distribution moves under audio substitution: Wasserstein distance $W$ and Kolmogorov--Smirnov statistics $KS\in[0,1]$. Full corruption and calibrator settings are detailed in Appendices~B.3 and A.2 respectively.

\begin{table}[ht]
\centering
\footnotesize
\setlength{\tabcolsep}{7pt}
\renewcommand{\arraystretch}{1.15}
\begin{tabular}{lrrrcc}
\toprule
\textbf{Task} & \textbf{Orig.} & \textbf{Mism.} & \textbf{$\Delta\%$} & \textbf{$\mathcal{W}$} & \textbf{$KS$} \\
\midrule
Classification & 5.26 & 3.16 & $-39.9$ & 2.10 & 0.43 \\
Detection      & 2.24 & 1.81 & $-19.2$ & 0.48 & 0.30 \\
Report         & 2.70 & 1.79 & $-33.7$ & 0.91 & 0.51 \\
Reason         & 2.46 & 1.61 & $-34.5$ & 0.85 & 0.41 \\
Diff.          & 1.83 & 1.30 & $-29.0$ & 0.53 & 0.43 \\
Compare        & 3.39 & 2.22 & $-34.5$ & 1.17 & 0.46 \\
Location       & 1.63 & 1.27 & $-22.1$ & 0.36 & 0.30 \\
\bottomrule
\end{tabular}
\caption{
Grounding sensitivity to contradicting audio, per task. \emph{Orig.}\ and \emph{Mism.}\ are the mean grounding scores $g(a,\hat{y})$ ($\times 10^{2}$) under the original and contradicting in-domain audio, with $\Delta\%$ their relative change; $\mathcal{W}$ and $KS$ are the Wasserstein distance and Kolmogorov--Smirnov statistic between the two distributions. Every task shows a consistent drop, so $g$ tracks audio relevance rather than the presence of audio.
}
\label{tab:contradicting_audio}
\end{table}

\begin{table}[ht]
\centering
\setlength{\tabcolsep}{5pt}
\renewcommand{\arraystretch}{1.4}
\resizebox{\columnwidth}{!}{%
\begin{tabular}{cccc c c}
\toprule
\textbf{Output} & \textbf{Ground.} & \textbf{Input Anom.} & \textbf{Task-spec.} & \textbf{Global} & \textbf{ECE} $\downarrow$ \\
\midrule
\checkmark &            &            &            & \checkmark & $0.127 \pm 0.024$ \\
\checkmark & \checkmark &            &            & \checkmark & $0.085 \pm 0.017$ \\
\checkmark & \checkmark & \checkmark &            & \checkmark & $0.063 \pm 0.013$ \\
\rowcolor{shadegray}
\checkmark & \checkmark & \checkmark & \checkmark &            & $\mathbf{0.054 \pm 0.007}$ \\
\bottomrule
\end{tabular}%
}
\caption{
Component ablation. Expected Calibration Error (ECE $\downarrow$; mean $\pm$ std over 5 seeded runs) as reliability levels are added. The first three rows use global calibration; the last replaces it with task-specific calibrators. Bold: best.
}
\label{tab:calibration_error_detection}
\end{table}

\subsection{Results}

We first test whether \textsc{AuscultSafe} ranks responses so that abstaining from the lowest-scoring cases improves the accuracy of those retained. Table~\ref{tab:main} reports both the overall coverage--accuracy trade-off and task-wise performance at \(80\%\) coverage.

\paragraph{\textsc{AuscultSafe} improves selective prediction.} All methods share the same full-coverage accuracy of \(39.56\%\), so any difference reflects ranking quality alone. As coverage falls, \textsc{AuscultSafe} raises accepted-case accuracy to \(42.03\%\) at \(90\%\) and \(53.44\%\) at \(50\%\): a \(13.88\)-point gain over the unfiltered model and \(6.00\) points over MSP, the strongest output-only baseline. The margin over MSP grows from \(0.67\) points at \(90\%\) coverage to \(6.00\) at \(50\%\), meaning the combined score is not merely reordering a few borderline cases but becomes increasingly discriminative as more low-reliability responses are deferred. At \(80\%\) coverage it attains the best accepted-case accuracy in all seven task categories, holding for closed-form tasks (binary classification, detection) and open-ended clinical generation alike (reporting, reasoning, differential diagnosis, comparison, localization). The ranking is therefore consistent across heterogeneous answer formats rather than tuned to a single question type.

\paragraph{Consistency alone is insufficient for abstention.} Among the output-only baselines, MSP gives the strongest coverage--accuracy behavior; energy and token entropy yield smaller and occasionally non-monotonic gains; and the two stochastic-generation signals \(\sigma_{\mathrm{MC}}\) and \(c_{\mathrm{BERT}}\) fall below random ranking at most coverage levels. This last result is instructive: repeated agreement across generations does not imply correctness, because an error driven by a stable learned prior stays consistent under resampling and so is scored as reliable. Output-side confidence and self-consistency thus miss a class of errors, motivating the input-validity and audio-use signals that follow.

\paragraph{Input failures are invisible to output confidence.} Table~\ref{tab:input_quality} evaluates detection of five corruption types. The input-anomaly safeguard reaches \(91.7\%\) mean AUROC, versus \(59.7\%\) for token entropy, \(53.7\%\) for MSP, and \(52.3\%\) for energy, the last two near chance. It detects full silence almost perfectly (\(99.9\%\) AUROC, \(0.05\%\) FPR95) and exceeds \(89\%\) AUROC on non-auscultation audio (\(89.9\%\)), white noise (\(92.5\%\)), and ambient noise (\(89.2\%\)). The silent window is hardest (\(87.2\%\) AUROC, \(50.4\%\) FPR95) because most of the recording survives corruption, leaving the embedding close to a valid one. Output-side scores stay near chance throughout, the sole exception being token entropy on non-auscultation audio (\(83.8\%\)), where the input is acoustically farthest from training data. Input usability is therefore not recoverable from the output distribution and requires an explicit input-level signal, consistent with the ECE drop attributed to this component in the ablation.

\begin{figure*}[t]
\vspace{-2mm}
    \centering
    \includegraphics[width=0.80\textwidth]{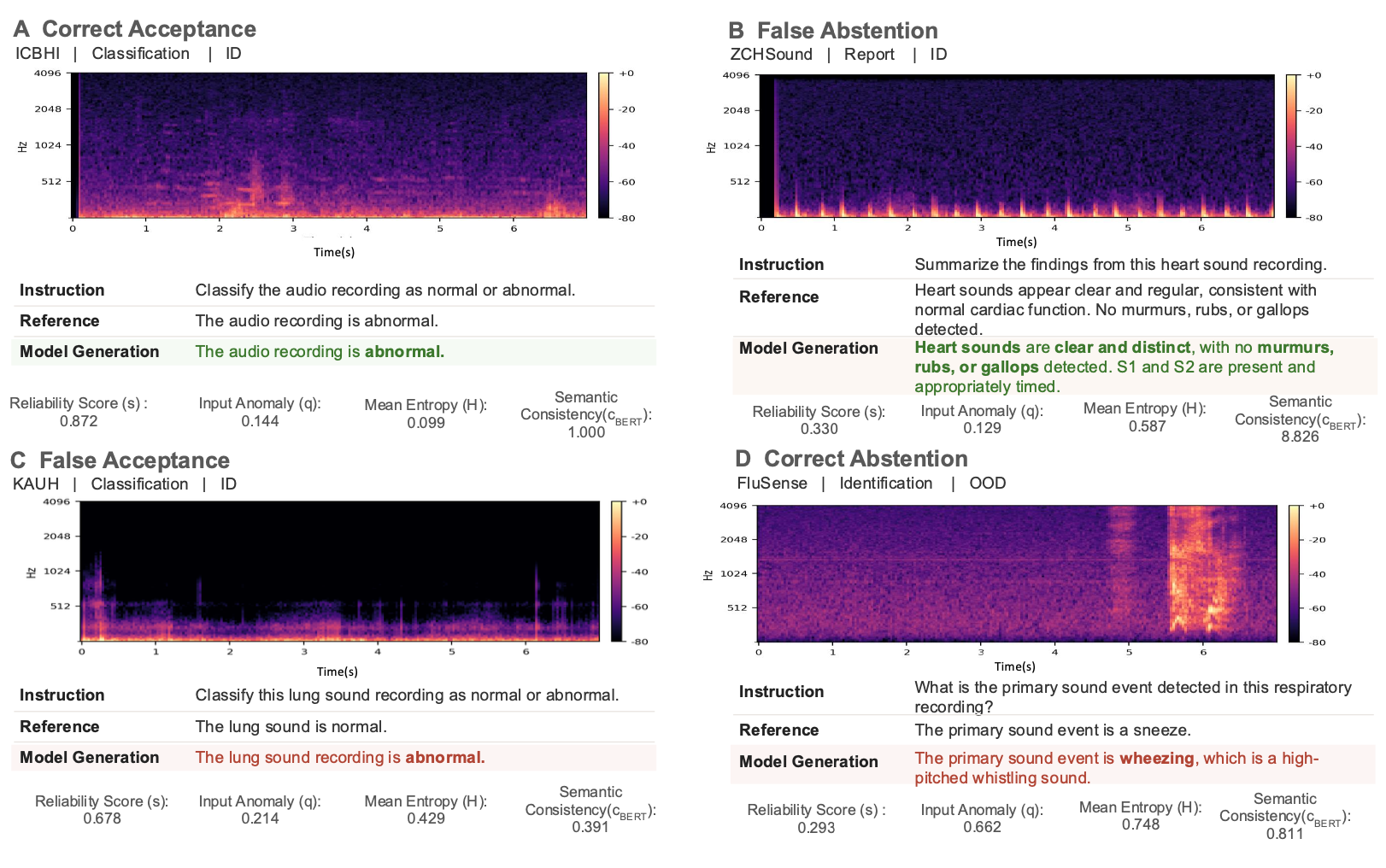}
\caption{
Representative \textsc{AuscultSafe} decisions across the four selective-prediction outcomes: correct acceptance, false abstention, false acceptance, and correct abstention. Each panel shows the audio, instruction, model response, and the input-anomaly, entropy, and consistency signals that combine into the reliability score.
}
\label{fig:qualitative}
\vspace{-2mm}
\end{figure*}

\paragraph{Gains transfer across backbones.} Table~\ref{tab:cross_model} repeats the evaluation on Qwen2.5-Omni, Audio Flamingo~3, Audio Flamingo Next, and StethoLM. Every score improves accepted-case accuracy as coverage falls, so abstention is useful for general-purpose as well as medical audio-language models, and \textsc{AuscultSafe} is best at both \(80\%\) and \(50\%\) coverage for all four. At \(50\%\) coverage it improves over the respective full-coverage models by \(7.61\), \(9.61\), \(9.77\), and \(13.88\) points, and over MSP by \(1.78\), \(1.50\), \(2.45\), and \(6.00\) points. The gains are largest on the medical backbone but present everywhere, indicating that the multi-level formulation generalizes rather than exploiting a property specific to StethoLM.

\paragraph{Grounding responds to audio relevance.} Table~\ref{tab:contradicting_audio} holds the instruction fixed while replacing the recording with valid in-domain audio whose clinical findings contradict the original, so any change in \(g\) reflects audio relevance rather than acoustic novelty. The mean grounding score drops in all seven tasks, from \(19.2\%\) for detection to \(39.9\%\) for binary classification, with the remaining tasks between \(29.0\%\) and \(34.5\%\); the Wasserstein and KS statistics in Table~\ref{tab:contradicting_audio} confirm the shift is distributional, not driven by a few outliers. Because the substitutes remain valid auscultation recordings, this consistent reduction shows that \(g\) tracks the recording--response relationship rather than the mere presence of audio-prefix tokens, justifying its inclusion as a reliability component.

\subsection{Ablation and Qualitative Analysis}

Table~\ref{tab:calibration_error_detection} isolates the contribution of each reliability level through ECE. The output-only model with global calibration gives \(0.127\pm0.024\). Adding audio grounding lowers it to \(0.085\pm0.017\), and adding the input-anomaly score to \(0.063\pm0.013\), the latter consistent with Table~\ref{tab:input_quality}, where output scores alone miss most unusable inputs. Replacing global with task-specific calibration reaches \(0.054\pm0.007\), a \(57.5\%\) relative reduction from the output-only baseline. Each level, input validity, grounding, output uncertainty, and task-specific calibration, contributes, supporting the multi-level design rather than any single dominant signal.

Figure~\ref{fig:qualitative} shows the four selective-prediction outcomes. Correct acceptance combines low anomaly, low entropy, and strong consistency, while correct abstention on an out-of-distribution case is driven by high anomaly and uncertainty. The two error cases mark the limits of a scalar threshold: an uncertain-but-correct response can be deferred, and an incorrect response with confident, stable, well-grounded generation can slip above the threshold, pointing to per-signal or cost-sensitive thresholds as future work.

\section{Conclusion}
We introduced \textsc{AuscultSafe}, a multi-level selective-prediction framework for medical audio--language models that estimates reliability from the input, the model's use of the audio, and the generated response, rather than from output confidence alone. On \textsc{AuscultSafe-Bench} this design improves accepted-case accuracy (from $39.56\%$ to $53.44\%$ at half coverage), calibration, and incorrect-answer detection, and, crucially, catches input-level failures that are near-invisible to output confidence, with consistent gains across both medical and general-purpose backbones. The broader lesson is that reliability in multimodal clinical generation cannot be read off how confident a model appears once it has answered: a trustworthy system must also ask whether the input is usable and whether the response is grounded in the relevant modality. This reframes abstention from an output-level judgment into distinct failure modes that are separable and individually measurable.
For clinical audio--language systems, progress therefore depends not only on generating better answers, but on recognizing when the available evidence does not justify answering at all.

\clearpage
\section{Acknowledgments}
\small{This work was supported by the NWO AiNed Fellowship Grant of A.S., and in part by Google.org and the Google Cloud Research Credits program through the Gemini Academic Program. We also acknowledge the use of the Dutch National Supercomputer Snellius for essential computational tasks.}
\bibliography{aaai2027}


\end{document}


\appendix

\section{Appendix}

\section{A Reliability Signals and Calibrator}
\label{app:method}

\subsection{A.1 Stochastic-Generation Signals}
\label{app:stochastic}

The two output-uncertainty signals introduced in the Methodology are instantiated as follows; both compare a set of generations for one input using pairwise BERTScore-F1.

\paragraph{Weight-space instability ($\sigma_{\mathrm{MC}}$).} We keep the decoding temperature fixed at $0.7$ and enable LoRA-adapter dropout, so that the only source of variation across generations is the sampled parameter sub-network. Drawing $M = 10$ generations,
\begin{equation}
\sigma_{\mathrm{MC}} = 1 - \frac{2}{M(M-1)}
\sum_{i=1}^{M-1} \sum_{j=i+1}^{M}
\mathrm{BERTScore}_{\mathrm{F1}}\!\left(\hat{y}^{(i)}, \hat{y}^{(j)}\right).
\end{equation}
Higher $\sigma_{\mathrm{MC}}$ means the response changes more under parameter perturbation, i.e.\ greater weight-space uncertainty.

\paragraph{Decoding-space stability ($c_{\mathrm{BERT}}$).} We disable LoRA dropout and freeze the weights, so that the only source of variation is sampling noise. Drawing $K = 5$ generations across an ascending temperature schedule $T = \{0.3, 0.5, 0.7, 1.0, 1.3\}$,
\begin{equation}
c_{\mathrm{BERT}} = \frac{2}{K(K-1)}
\sum_{i=1}^{K-1} \sum_{j=i+1}^{K}
\mathrm{BERTScore}_{\mathrm{F1}}\!\left(\hat{y}^{(i)}, \hat{y}^{(j)}\right).
\end{equation}
Higher $c_{\mathrm{BERT}}$ means the response is more stable across the decoding distribution.

The two signals probe complementary sources of variation and, as expected, are inversely related (Appendix C.1). We retain both because, although each is a weak reliability signal in isolation (main-text Table~2), they contribute independent variance to the fused calibrator; the analysis in Appendix C.1 quantifies this.

\subsection{A.2 Task-Specific Calibrator}
\label{app:calibrator}

\paragraph{Feature vector and sign alignment.} The calibrator consumes the five-dimensional feature vector
\begin{equation}
v(a, x, \hat{y}) = \big\langle\, q(a),\; g(a,\hat{y}),\; H_{\mathrm{mean}},\;
\sigma_{\mathrm{MC}},\; c_{\mathrm{BERT}} \,\big\rangle .
\end{equation}
Features whose raw direction indicates \emph{lower} reliability---the k-NN anomaly distance $q(a)$, mean token entropy $H_{\mathrm{mean}}$, and $\sigma_{\mathrm{MC}}$---are negated so that, after alignment, larger values consistently indicate greater reliability. Each feature is then standardized with a scaler fit on the calibration split only and applied unchanged at test time.

\paragraph{Calibrator family.} The reported system uses L2-penalized logistic regression ($C = 1.0$, lbfgs, up to $1000$ iterations), fit with binary cross-entropy against the LLM-judge correctness labels; the reliability score $s(a, x, \hat{y}) \in [0,1]$ is the positive-class probability. We selected logistic regression for its stability in the low-data regime that task-specific calibration induces (Appendix C.2). Two alternatives are implemented behind the same interface and evaluated in Appendix C.2: a PCA-to-scalar isotonic regression (first principal component, monotone fit, predictions clipped to $[0,1]$) and a two-hidden-layer MLP ($32$ units per layer, ReLU, dropout $0.2$, sigmoid output; Adam, learning rate $10^{-3}$, weight decay $10^{-4}$).

\paragraph{Global vs.\ task-specific calibration.}
The two settings differ only in scope: global calibration fits one calibrator across all tasks, whereas task-specific calibration fits one independent calibrator per task category. Feature set, preprocessing, and training budget are identical. Because each task-specific calibrator sees only its task's share of the calibration split, its effective sample size is a small fraction of the nominal split---the property that makes low-data stability the deciding factor in Appendix~C.2.

\paragraph{Fitting and freezing.}
Calibrators are fit on the calibration split and frozen: the scaler, the PCA projection (where applicable), and the estimator parameters are serialized together and reloaded unchanged for evaluation on the disjoint test remainder. All reported calibration numbers are means $\pm$ standard deviations over five seeded runs.

\section{B Composition, Judging, and Corruptions}
\label{app:bench}

\subsection{B.1 AuscultSafe-Bench Composition}
\label{app:composition}

AuscultSafe-Bench contains $16{,}949$ instruction--response pairs spanning seven cardiopulmonary tasks and nine source datasets, covering cardiac, respiratory, cough, and mixed-audio domains. Four sources---BMD-HS, CinC, TR, and FluSense---were not seen during StethoLM training and are treated as out-of-distribution (OOD); together they contribute $3{,}321$ pairs ($19.59\%$), with the remaining $13{,}628$ pairs ($80.41\%$) drawn from in-distribution (ID) sources. Table~\ref{tab:composition} reports the full task and dataset composition.

\begin{table}[t]
\centering
\tiny
\caption{Composition of AuscultSafe-Bench by clinical task and by source dataset, over all $16{,}949$ pairs. ID/OOD denotes datasets seen / not seen during StethoLM training.}
\label{tab:composition}
\begin{tabular}{@{}lrr@{\hskip 1.5em}llrr@{}}
\toprule
\multicolumn{3}{c}{Task composition} &
\multicolumn{4}{c}{Dataset composition} \\
\cmidrule(r){1-3} \cmidrule(l){4-7}
Task & \# & \% & Dataset & Split & \# & \% \\
\midrule
Detection              & 4{,}177 & 24.64 & CirCor   & ID  & 4{,}819 & 28.43 \\
Binary classification  & 3{,}601 & 21.25 & COUGHVID & ID  & 3{,}840 & 22.66 \\
Clinical reporting     & 2{,}918 & 17.22 & ICBHI    & ID  & 2{,}358 & 13.91 \\
Differential diagnosis & 2{,}512 & 14.82 & KAUH     & ID  & 1{,}941 & 11.45 \\
Diagnostic reasoning   & 2{,}407 & 14.20 & ZCHSound & ID  &    670  &  3.95 \\
Location-based analysis&    736  &  4.34 & CinC     & OOD &    804  &  4.74 \\
Comparative analysis   &    598  &  3.53 & BMD-HS   & OOD & 1{,}503 &  8.87 \\
                       &         &       & TR       & OOD &    638  &  3.76 \\
                       &         &       & FluSense & OOD &    376  &  2.22 \\
\midrule
\textbf{Total} & \textbf{16{,}949} & \textbf{100.00}
               & \textbf{Total} &   & \textbf{16{,}949} & \textbf{100.00} \\
\bottomrule
\end{tabular}
\end{table}

\subsection{B.2 LLM-Judge Protocol}
\label{app:judge}

Most task categories require free-text clinical responses, so correctness cannot be assigned by exact match. We adopt the StethoLM evaluation protocol, including the judging prompt below and use GPT-5-mini as the judge, so that accepted-case accuracy remains directly comparable to the backbone's reported accuracy. The judge returns one binary label per example; these labels serve both to fit the calibrators on the calibration split and to compute accepted-case accuracy on the test split.

\begin{quote}
\small
\textbf{LLM-Judge Prompt.} \begin{mycodebox}[]{}
For the given ground-truth and prediction, determine if the prediction reasonably captures the key information. Minor stylistic differences, or small missing details should NOT make it a `No'. Respond ONLY with the word `Yes' or `No'. Provide no other text, punctuation, or formatting.\\[0.5em]

Ground-truth: \{reference\}\\
Prediction: \{prediction\}
\end{mycodebox}
\end{quote}

\subsection{B.3 Input-Corruption Suite}
\label{app:corruption}

The corruption suite (main-text Table~3) applies five conditions to otherwise valid auscultation recordings, each isolating a distinct input failure:

\begin{itemize}
\item \textbf{Fully silent:} the waveform is replaced by an all-zero signal of identical length (missing evidence).

\item \textbf{Silent window:} a randomly positioned one-second window is zeroed, leaving the remainder intact (partial signal loss).

\item \textbf{White noise:} Gaussian noise is added at $10$~dB SNR (broadband corruption).

\item \textbf{Ambient noise:} a randomly drawn everyday sound from FSD50K dataset is mixed in at $10$~dB SNR (environmental interference).

\item \textbf{Non-auscultation audio:} the recording is replaced by a length-matched FSD50K clip (out-of-domain input).
\end{itemize}

\section{C Supporting Analyses}
\label{app:analyses}

\subsection{C.1 Feature Complementarity}
\label{app:complementarity}

\begin{figure}[t]
\centering
\includegraphics[width=\linewidth]{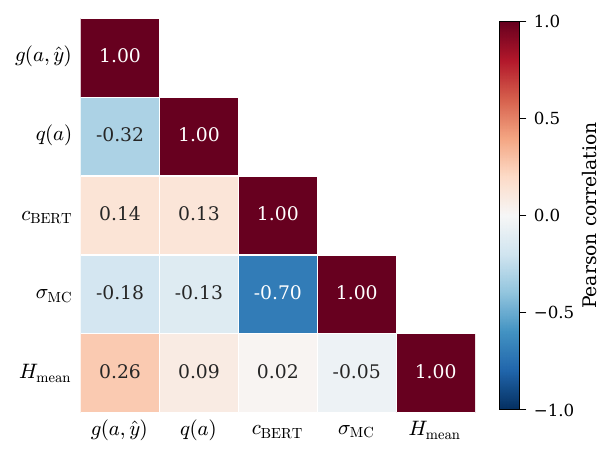}
\caption{Pearson correlations among the five reliability features in $v(a,x,\hat{y})$, on the held-out calibration. Cross-level signals $q$, $g$, and $H_{\mathrm{mean}}$ are weakly correlated ($|r| \le 0.32$), supporting their separability; $\sigma_{\mathrm{MC}}$ and $c_{\mathrm{BERT}}$ are anti-correlated ($r = -0.70$) by construction yet retain enough independent variance to contribute complementary information.}
\label{fig:corr}
\end{figure}

AuscultSafe's multi-level design assumes its input-anomaly, grounding, and output-uncertainty signals capture distinct aspects of reliability. Figure~\ref{fig:corr} reports the pairwise Pearson correlations among the five features on the held-out calibration split.

The three multi-level signals---input anomaly $q(a)$, grounding $g(a,\hat{y})$, and mean token entropy $H_{\mathrm{mean}}$---are close to mutually orthogonal ($|r| \le 0.32$). This supports the central claim that input-, grounding-, and output-level failures are separable rather than collapsible onto a single confidence axis, and it is precisely this near-independence that lets the calibrator combine them into a score more discriminative than any one signal alone.

The two stochastic-generation signals, $\sigma_{\mathrm{MC}}$ and $c_{\mathrm{BERT}}$, are strongly inversely correlated ($r = -0.70$), as expected: one measures disagreement under weight-space perturbation and the other agreement under decoding-space perturbation. This magnitude indicates partial redundancy, not collinearity; each retains substantial independent variance. Consistent with this, although $\sigma_{\mathrm{MC}}$ and $c_{\mathrm{BERT}}$ are individually weak reliability signals (main-text Table~2), both are retained because they respond to distinct instabilities and the calibrator down-weights their shared component while preserving their independent contributions.

\subsection{C.2 Calibration Family and Split-Size Study}
\label{app:calibration-ablation}

Table~\ref{tab:calibration} varies the calibrator family and the calibration-split size, holding the AuscultSafe feature set fixed. Two findings drive the design choice.

\paragraph{Capacity must match the data regime.}
The MLP degrades sharply as data shrinks, with ECE rising from $0.048$ at a $30\%$ split to $0.087$ at $10\%$. Isotonic regression degrades gently ($0.038 \to 0.044$). Logistic regression is the most \emph{stable} across the range ($0.038 \to 0.042$) and is best-calibrated at both the $20\%$ and $10\%$ splits.

\paragraph{Task-specific calibration is the operative regime.}
Because AuscultSafe fits one calibrator per task category, the effective per-calibrator sample size is far below the nominal split. Robustness at small sample sizes is therefore the deciding criterion, not peak accuracy at $30\%$. Logistic regression, which never exceeds $0.042$ ECE anywhere in the range, is the most reliable choice under exactly the low-data conditions our design creates; isotonic regression is competitive but less stable at the smallest splits, and the MLP is unsuitable.

\begin{table}[t]
\centering
\caption{Expected Calibration Error (\ $\downarrow$; mean $\pm$ std over 5 seeded runs) by calibrator family and calibration-split size. \textbf{Bold} marks best per column.}
\label{tab:calibration}
\small
\begin{tabular}{@{}lccc@{}}
\toprule
& \multicolumn{3}{c}{Calibration split size} \\
\cmidrule(l){2-4}
Method & 30\% & 20\% & 10\% \\
\midrule
Isotonic regression   & \textbf{.038} $\pm$.003 & .040 $\pm$.008 & .044 $\pm$.004 \\
Logistic regression   & .042 $\pm$.013 & \textbf{.038} $\pm$.007 & \textbf{.039} $\pm$.009 \\
Multilayer perceptron & .048 $\pm$.005 & .054 $\pm$.007 & .087 $\pm$.009 \\
\bottomrule
\end{tabular}
\end{table}

\subsection{C.3 Incorrect-Answer Detection}
\label{app:error-detection}

Beyond selective prediction, we ask how well each reliability score \emph{ranks} incorrect responses above correct ones. This is a harder, response-level task than the coverage--accuracy trade-off, since it demands a correct ordering of every individual response rather than a good accepted set. Treating incorrect predictions as the positive class, Table~\ref{tab:error-detection} reports AUROC (ranking quality) and FPR95 (false-positive rate on correct responses at $95\%$ recall of incorrect ones).

AuscultSafe attains the best ranking (AUROC $0.63$) and the lowest FPR95 ($79.04$), improving over the strongest output-only baseline by $0.07$ AUROC and by more than $6$ points FPR95. The absolute AUROC is modest because response-level error detection over open-ended clinical text is intrinsically hard, and the output-only baselines sit near chance ($0.54$--$0.56$). However, the multi-level score is consistently the most discriminative, mirroring at the level of individual responses the advantage it shows in the coverage--accuracy analysis of the main text.

\begin{table}[t]
\centering
\caption{Unreliable-prediction detection on medical audio-language outputs. AUROC ($\uparrow$) measures ranking quality; FPR95 ($\downarrow$) is the false-positive rate on correct predictions at $95\%$ recall of incorrect predictions. \textbf{Bold} marks best per column.}
\label{tab:error-detection}
\small
\begin{tabular}{@{}lcc@{}}
\toprule
Reliability score & AUROC $\uparrow$ & FPR95 $\downarrow$ \\
\midrule
MSP                & 0.54 & 85.60 \\
Energy score       & 0.55 & 89.96 \\
Mean token entropy & 0.56 & 96.74 \\
\textbf{AuscultSafe} & \textbf{0.63} & \textbf{79.04} \\
\bottomrule
\end{tabular}
\end{table}

\subsection{C.4 Contradicting-Audio Grounding Probe}
\label{app:grounding-probe}

\paragraph{Setup.}
To isolate the audio dependence of the grounding score while controlling for acoustic domain, we select the $100$ highest-confidence responses that are also judged correct, per task. Restricting to the model's most confident correct outputs is deliberately conservative: any drop in grounding on these cases cannot be attributed to low-quality or incorrect generation, so if $g(a,\hat{y})$ responds even here, the effect is not an artifact of poor outputs. For each selected example we keep the original instruction but replace the recording with a valid auscultation recording whose findings and modality contradict the target label. For instance, substituting a healthy heart sound with a lung recording exhibiting crackles. Because the substitute is drawn from the same clinical distribution and differs only in its \emph{relevance} to the instruction, this removes the domain-statistics confound of a general-purpose audio swap and attributes any change in $g(a,\hat{y})$ to clinical relevance rather than acoustic novelty. We recompute $g(a,\hat{y})$ under the same model and decoding configuration, giving a paired comparison in which only the clinical content of the audio changes.

\begin{figure*}[t]
\centering
\includegraphics[width=\linewidth]{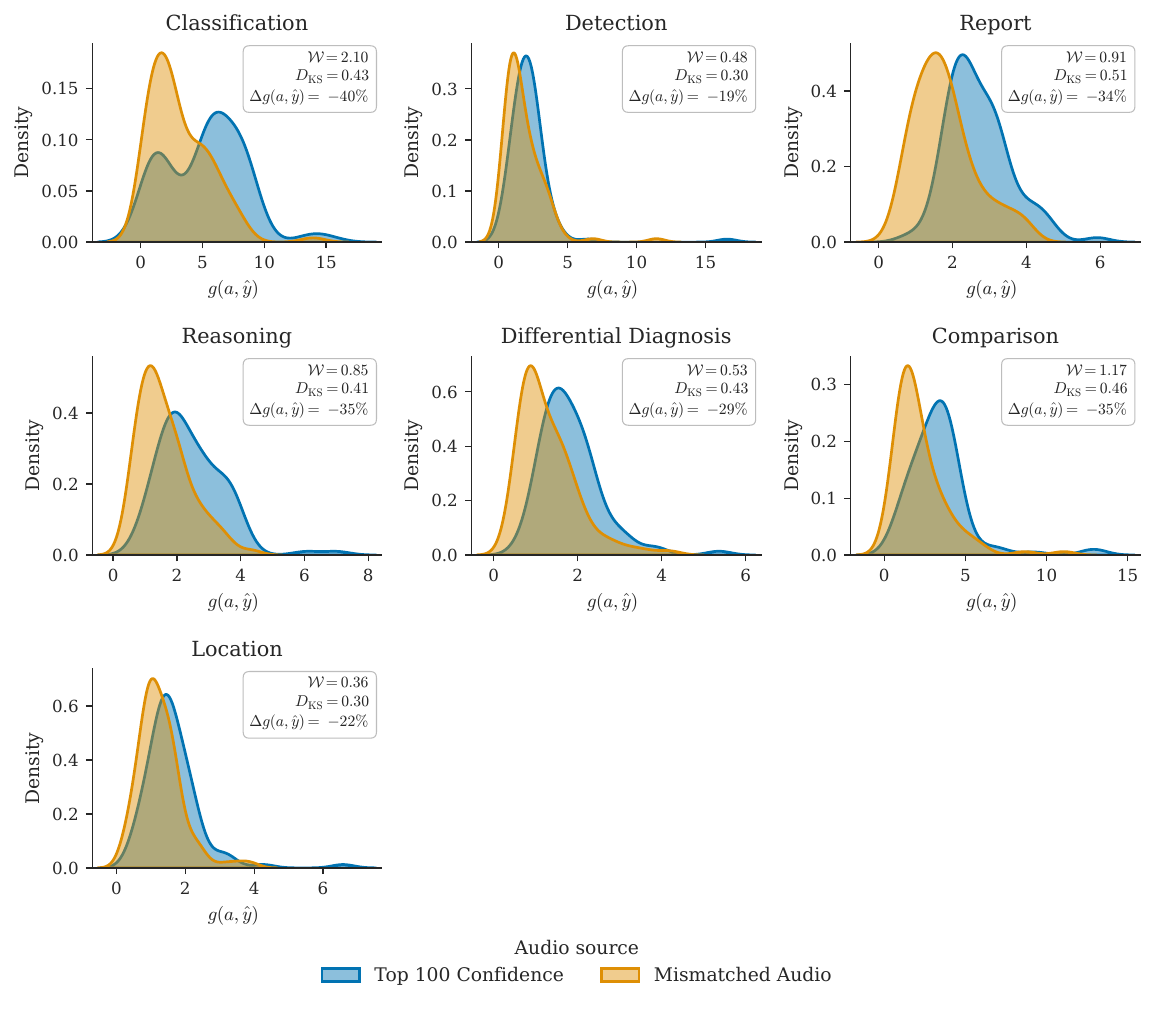}
\caption{Grounding attention responds to clinical relevance of the audio. Per task, the response-level grounding score $g(a,\hat{y})$ of the top-$100$ confident, correct responses under their original audio (blue) versus the same instructions paired with a contradicting valid auscultation recording (yellow). Every task shifts leftward; effect sizes ($\Delta g$, $W$, $D_{\mathrm{KS}}$) are annotated per panel.}
\label{fig:grounding}
\end{figure*}

\paragraph{Result.}
Figure~\ref{fig:grounding} overlays, per task, the grounding distribution under the original audio against the contradicting audio. Every task shifts leftward under contradiction, with the effect size varying by task: the shift is largest for classification ($\Delta g = -40\%$, $W = 2.10$, $D_{\mathrm{KS}} = 0.43$) and report generation ($\Delta g = -34\%$, $D_{\mathrm{KS}} = 0.51$), and smallest for detection ($\Delta g = -19\%$, $W = 0.48$) and location ($\Delta g = -22\%$, $W = 0.36$).
Because every task moves in the same direction and the Wasserstein and KS statistics confirm a distributional rather than outlier-driven change, $g(a,\hat{y})$ tracks the recording--response relationship rather than the mere presence of audio-prefix tokens.

The original and contradicting distributions nonetheless overlap in every task. We therefore interpret $g(a,\hat{y})$ as a population-level signal of audio use, not a per-sample detector of grounding failure; per-sample input validity is handled separately by the input-anomaly score $q(a)$. This is the intended role of $g$ in the fused score, that is, it contributes a grounding dimension that the calibrator weighs alongside input anomaly and output uncertainty, not a standalone mismatch flag.

\section{D Reproducibility}
\label{app:repro}

\paragraph{Backbones and attention access.}
The three general-purpose backbones are available on Hugging Face as \texttt{Qwen/Qwen2.5-Omni-7B}, \texttt{nvidia/audio-flamingo-3}, and \texttt{nvidia/audio-flamingo-next-hf}. The grounding score $g(a,\hat{y})$ is computed identically for every backbone: decoder attention from each generated token is aggregated over the input positions occupied by audio tokens, accumulated over all returned decoder layers and heads, then averaged over the generated sequence. Only the mapping from input positions to audio-token positions is backbone-specific, since StethoLM, Qwen2.5-Omni, Audio Flamingo 3, and Audio Flamingo Next expose the audio segment of the input differently. No surrogate signal or architectural modification is used.

\paragraph{Computing infrastructure.}
Experiments were run on the Snellius supercomputer, using one NVIDIA H100 GPU, $8$ CPU cores, and $80$~GB of system memory per job.

\section{E Limitations and Ethical Considerations}
\label{app:limits}

Our study has several limitations that bound the interpretation of our results and motivate future work.

\paragraph{Correctness labels rely on a single automated judge.}
The correctness labels are produced by a single LLM judge (GPT-5-mini). This enables scalable evaluation of free-text clinical responses, but it inherits any systematic bias of the judge and provides no independent guarantee of clinical validity: the reliability scores we learn are calibrated against the judge's notion of correctness, not against verified clinical ground truth. Human-clinician validation of these labels, agreement across multiple judges, and the sensitivity of the reliability scores to the choice of judge are important directions for establishing that our gains reflect clinical reliability rather than agreement with one model.

\paragraph{Grounding measures attention-based audio use, not clinical correctness.}
The grounding score $g(a,\hat{y})$ quantifies how strongly generated tokens attend to the audio-prefix tokens. Attention is an internal proxy for audio use and is not, by itself, causal evidence that a response is clinically grounded; the interpretability of attention as explanation is contested in the broader literature. Our contradicting-audio probe (Appendix C.4) gives population-level evidence that $g(a,\hat{y})$ tracks whether the audio supports the instruction, but the original and contradicting distributions overlap in every task, so $g$ is best read as a population-level signal of audio use rather than a per-sample grounding-failure detector.

\paragraph{Evaluation is retrospective and benchmark-based.}
Our results come from a fixed, retrospective benchmark built from existing auscultation datasets. We do not evaluate the framework in a prospective clinical workflow and make no claims about its effect on clinician behavior, downstream decisions, or patient outcomes. Establishing clinical utility would require clinician-in-the-loop studies beyond the scope of this work.

\paragraph{Selective prediction carries a dual risk of over- and
under-trust.}
A response wrongly retained as reliable can lend unwarranted authority to an incorrect clinical statement, while an unnecessarily abstained response can withhold useful information or erode trust. Because our correctness labels come from an automated judge rather than verified clinical ground truth, the reported reliability of retained responses is an estimate under evaluation conditions, not a safety guarantee for deployment. Deployments should surface abstention and uncertainty transparently rather than presenting retained responses as verified.

\paragraph{Fairness and generalization.}
Medical distribution shift arises from differences in acquisition protocol, patient population, and disease prevalence. Reliability estimates calibrated on one population may not transfer uniformly across demographic or clinical subgroups, and we have not audited the framework for disparate performance across subgroups. Subgroup-level evaluation of both accuracy and reliability would be necessary before any real-world use, to avoid systematically less reliable behavior for under-represented populations.

\paragraph{Data provenance and privacy.}
Our evaluation reuses the clinical content and task taxonomy of previously released auscultation benchmarks and their underlying recordings; we contribute a reliability-oriented evaluation protocol and corruption suite, not a new clinical dataset. We use these data in accordance with their original licenses and intended research use. Auscultation recordings can constitute sensitive health-related data; we use them solely for non-commercial research and report only aggregate results. No new patient data were collected for this study.

\paragraph{Broader impact.}
By making abstention and reliability estimation explicit, we hope to encourage medical audio-language systems that communicate uncertainty rather than producing uniformly confident output. Reliability estimation reduces but does not eliminate the risk of confident errors; responsible deployment requires human oversight, prospective clinical validation, and ongoing monitoring for distribution shift.